\documentclass[conference]{IEEEtran}

\usepackage{cite}
\usepackage{amsmath,amssymb,amsfonts}
\usepackage{graphicx}
\usepackage{textcomp}
\usepackage{xcolor}
\usepackage{booktabs}
\usepackage{array}
\usepackage{multirow}
\usepackage{url}
\graphicspath{{figures/}}
\usepackage{tikz}
\usetikzlibrary{positioning,shapes.geometric,shapes.symbols,arrows.meta,calc,decorations.pathreplacing}

\newif\ifshownotes
\shownotestrue

\newcounter{takeaway}

\usepackage[most]{tcolorbox}

\definecolor{keyborder}{RGB}{205,165,180}
\definecolor{keybg}{RGB}{252,243,246}

\newcommand{\keyfinding}[2]{%
    \refstepcounter{takeaway}%
    \begin{tcolorbox}[
        colback=keybg,
        colframe=keyborder,
        coltext=black,
        boxrule=0.6pt,
        arc=3pt,
        left=5pt,
        right=5pt,
        top=4pt,
        bottom=4pt,
        before skip=5pt,
        after skip=5pt,
        boxsep=0pt
    ]
        \small
        \textbf{Key finding \thetakeaway: #1.} #2
    \end{tcolorbox}%
}

\newcommand{\sys}{Cetus}

\begin{document}
\title{Cetus: \textbf{C}haracterizing \textbf{E}nergy-Efficient
Multi-\textbf{T}enant MoE Deployment
Decisions on Limited Heterogeneo\textbf{us} Resources}

%
\author{
\IEEEauthorblockN{Helya Hosseini, Sanjali Yadav, and Bahar Asgari}
\IEEEauthorblockA{\small University of Maryland, College Park}}


\maketitle
\thispagestyle{plain}\pagestyle{plain}

 \begin{abstract}
Multi-tenant serving of large language models (LLMs) on resource-constrained heterogeneous workstations can improve resource utilization and aggregate throughput, but energy-efficient resource allocation under diverse tenant latency requirements remains challenging. Mixture-of-Experts (MoE) execution strategies distribute computation and memory differently across GPUs and CPUs, enabling flexible resource allocation and GPU sharing while expanding the deployment design space. \sys{} characterizes execution strategies across ten MoE
models and one dense model. Our measurements reveal
that latency-optimal configurations can incur higher
energy consumption and that independently optimizing
tenant configurations can reduce system-wide efficiency. Across 580 deployment scenarios, \sys{} compares conventional placement approaches and LLM-based agents under five levels of system knowledge, ranging from hardware and model specifications to comprehensive empirical measurements. GPU sharing reduces optimal power by at least 5\% in 36\% of power-minimizing multi-tenant scenarios. With hardware and model specifications alone, agents identify deployments within 5\% of the reference power optimum in 50--63\% of the 494 power-minimizing scenarios, compared with 39\% for both the best heuristic and exact search under estimated costs. Selectively profiling four configurations increases the near-optimal rate to 70\% at a median cost of 1.7 GPU-hours, matching or exceeding the performance of all agents without candidate-specific measurements.

\end{abstract}


\section{Introduction}
\label{sec:intro}


\suppressfloats[t]  

\begin{figure}[t]
    \centering
    \includegraphics[width=\columnwidth]{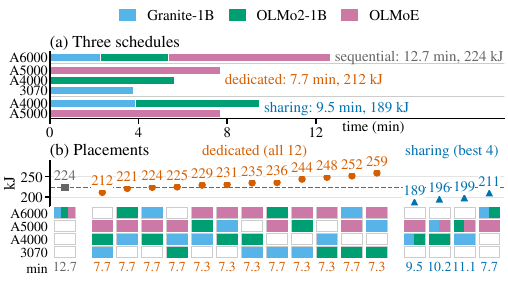}
    \vspace{-11pt}
    \caption{Performance and energy trade-offs of multi-tenant
    deployment. (a) Sequential execution and concurrent execution
    on dedicated or shared GPUs
    (4,096 requests per model, batch size 32).
    (b) GPU energy (top) and completion time (bottom) of each
    placement: sequential, all 12 on dedicated GPUs, and the best
    four of 18 with GPU sharing (the other 14: 212--266\,kJ, four below sequential).
    Tiles show which model runs on which GPU; split tiles
    indicate GPU sharing (sequential: one model after another). Results are composed from single-model
    measurements, summing busy times for shared GPUs.}
    \label{fig:mt}
    \vspace{-15pt}
\end{figure}

While large-scale LLM serving systems distribute workloads across
GPU clusters, research laboratories and small organizations often
rely on a few heterogeneous GPUs and host CPUs.
Resource constraints can cause long queueing delays despite low
GPU utilization~\cite{jeon2019philly,weng2022mlaas}, while
sequential serving incurs repeated model loading
overheads~\cite{fu2024serverlessllm,patke2024qlm}.
Concurrent serving can improve resource utilization and aggregate
throughput without additional
hardware~\cite{li2023alpaserve,duan2024muxserve,yu2025prism}.
Fig.~\ref{fig:mt}a illustrates these benefits for a four-GPU
workstation, composed from single-model measurements:
concurrently serving three models on smaller GPUs reduces
completion time by 39\% relative to sequential execution on a
larger GPU, while sharing a GPU between two models frees an
additional GPU and still reduces completion time by 25\%.
However, energy efficiency is increasingly important in LLM
serving~\cite{samsi2023words,stojkovic2024greener,
fernandez2025energy,wilkins2024offline,mlenergy}, and higher
throughput does not necessarily reduce energy consumption.
Across 30 concurrent placements of the three models, GPU energy ranges from 189 to 266\,kJ, versus 224\,kJ for sequential execution. The fastest placements on dedicated GPUs consume at least 21\% more energy than the lowest-energy placement, which exploits GPU
sharing (Fig.~\ref{fig:mt}b).
These trade-offs motivate energy-aware deployment under
tenant-specific latency constraints.
\providecommand{\claudeicon}{\tikz[baseline=-0.6ex]{\fill[orange!85!red] (0,0) circle (1.6mm);
  \foreach \a in {0,22.5,...,337.5} \draw[white, line width=0.45pt] (0,0) -- (\a:1.15mm);}}
\providecommand{\codexicon}{\tikz[baseline=-0.6ex]{\fill[black!85, rounded corners=0.6pt] (-1.6mm,-1.6mm) rectangle (1.6mm,1.6mm);
  \draw[white, line width=0.45pt] (-1.0mm,0.6mm) -- (-0.2mm,0) -- (-1.0mm,-0.6mm); \draw[white, line width=0.45pt] (0.1mm,-0.7mm) -- (1.0mm,-0.7mm);}}
\providecommand{\roboticon}{\tikz[baseline=-0.6ex]{\draw[fill=blue!15, rounded corners=0.4pt] (-1.5mm,-1.2mm) rectangle (1.5mm,1.0mm);
  \fill (-0.6mm,0) circle (0.25mm); \fill (0.6mm,0) circle (0.25mm); \draw[line width=0.3pt] (-0.5mm,-0.6mm) -- (0.5mm,-0.6mm);
  \draw[line width=0.4pt] (0,1.0mm) -- (0,1.5mm); \fill[orange!80!red] (0,1.65mm) circle (0.25mm);}}
\providecommand{\serversicon}{\tikz[baseline=-0.6ex]{\foreach \y in {0,1,2} {\draw[fill=gray!25, rounded corners=0.3pt]
  (-1.5mm,-1.6mm+\y*1.1mm) rectangle (1.5mm,-0.7mm+\y*1.1mm); \fill[green!50!black] (1.0mm,-1.15mm+\y*1.1mm) circle (0.18mm);}}}
\providecommand{\rulesicon}{\tikz[baseline=-0.6ex]{\draw[fill=yellow!15, rounded corners=0.3pt] (-1.4mm,-1.7mm) rectangle (1.4mm,1.7mm);
  \foreach \y in {-0.9,0,0.9} {\fill (-0.8mm,\y mm) circle (0.2mm); \draw[line width=0.35pt] (-0.4mm,\y mm) -- (1.0mm,\y mm);}}}
\providecommand{\searchicon}{\tikz[baseline=-0.6ex]{\draw[line width=0.6pt] (-0.35mm,0.35mm) circle (1.05mm);
  \draw[line width=0.9pt] (0.4mm,-0.4mm) -- (1.5mm,-1.5mm);}}
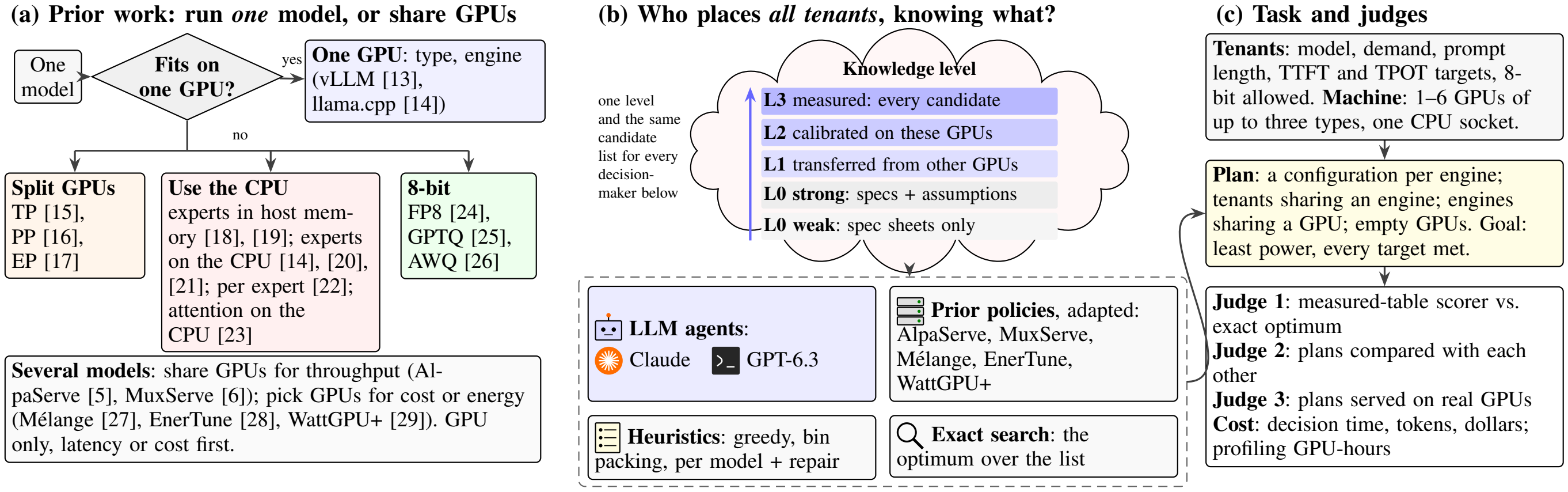
\begin{figure*}[t]
\centering
\begin{tikzpicture}[
  font=\scriptsize, >={Stealth[length=1.7mm]},
  box/.style={draw, rounded corners=1.5pt, align=left, inner sep=2.2pt, fill=#1, font=\scriptsize},
  box/.default=white,
  q/.style={draw, diamond, aspect=2.2, align=center, inner sep=0.4pt, fill=gray!12, font=\scriptsize\bfseries},
  lab/.style={font=\footnotesize\bfseries, anchor=north west},
  arr/.style={->, semithick, draw=black!75},
  dm/.style={draw, rounded corners=1.5pt, align=left, inner sep=2.2pt, text width=#1, fill=gray!5, font=\scriptsize},
  lvl/.style={draw=none, fill=#1, rounded corners=0.8pt, minimum height=3.1mm, inner sep=0.8pt,
              font=\fontsize{6.3}{7}\selectfont, align=left, text width=3.35cm},
]
\node[lab] at (0,0) {(a) Prior work: run \emph{one} model, or share GPUs};
\node[box=gray!6, align=center] (in) at (0.55,-0.95) {One\\model};
\node[q] (fit) at (2.15,-0.95) {Fits on\\one GPU?};
\node[box=blue!6, text width=2.6cm, anchor=west] (one) at (3.5,-1.0)
  {\textbf{One GPU}: type, engine\\(vLLM~\cite{kwon2023vllm}, llama.cpp~\cite{llamacpp})};
\draw[arr] (in) -- (fit);
\draw[arr] (fit) -- node[above, font=\tiny]{yes} (one);
\node[box=orange!8, text width=1.45cm, anchor=north west] (split) at (0.05,-2.05)
  {\textbf{Split GPUs}\\TP~\cite{shoeybi2019megatron},\\PP~\cite{huang2018gpipe}, EP~\cite{lepikhin2020gshard}};
\node[box=red!6, text width=2.35cm, anchor=north west] (cpu) at (1.85,-2.05)
  {\textbf{Use the CPU}\\experts in host memory~\cite{xue2024moeinfinity,eliseev2023fast}; experts on the
   CPU~\cite{kamahori2025fiddler,chen2025ktransformers,llamacpp}; per expert~\cite{zhong2025hybrimoe};
   attention on the CPU~\cite{cao2025moelightning}};
\node[box=green!7, text width=1.4cm, anchor=north west] (q8) at (4.6,-2.05)
  {\textbf{8-bit}\\FP8~\cite{micikevicius2022fp8},\\GPTQ~\cite{frantar2022gptq}, AWQ~\cite{lin2023awq}};
\coordinate (bus) at (2.15,-1.8);
\draw[semithick, draw=black!75] (fit.south) -- (bus);
\draw[semithick, draw=black!75] (bus -| split.north) -- node[pos=0.42, above, font=\tiny]{no} (bus -| q8.north);
\foreach \n in {split, cpu, q8} \draw[arr] (bus -| \n.north) -- (\n.north);
\node[box=gray!4, text width=6.0cm, anchor=north west] (multi) at (0.05,-4.15)
  {\textbf{Several models}: share GPUs for throughput (AlpaServe~\cite{li2023alpaserve}, MuxServe~\cite{duan2024muxserve});
   pick GPUs for cost or energy (M\'elange~\cite{griggs2024melange}, EnerTune~\cite{enertune2026},
   WattGPU+~\cite{wattgpuplus2026}). GPU only, latency or cost first.};

\node[lab] at (6.75,0) {(b) Who places \emph{all tenants}, knowing what?};
\node[draw, cloud, cloud puffs=14, aspect=1.9, fill=pink!12, minimum width=5.1cm, minimum height=2.8cm, inner sep=0pt]
  (brain) at (10.45,-1.80) {};
\node[font=\fontsize{6.3}{7}\selectfont\bfseries] at (10.45,-0.88) {Knowledge level};
\node[lvl=blue!28, anchor=north] (L3) at (10.45,-1.07) {\textbf{L3} measured: every candidate};
\node[lvl=blue!20, below=0.35mm of L3] (L2) {\textbf{L2} calibrated on these GPUs};
\node[lvl=blue!13, below=0.35mm of L2] (L1) {\textbf{L1} transferred from other GPUs};
\node[lvl=gray!14, below=0.35mm of L1] (L0s) {\textbf{L0 strong}: specs + assumptions};
\node[lvl=gray!8, below=0.35mm of L0s] (L0w) {\textbf{L0 weak}: spec sheets only};
\draw[->, thick, draw=blue!60] ([xshift=-1.2mm]L0w.south west) -- ([xshift=-1.2mm]L3.north west);
\node[font=\tiny, align=left, anchor=west, text width=0.95cm] at (6.75,-1.75) {one level and the same candidate list for every decision-maker below};
\node[dm=3.15cm, fill=blue!8, anchor=north west, minimum height=1.32cm] (llm) at (6.75,-3.35)
  {\roboticon\ \textbf{LLM agents}:\\[2pt]\claudeicon\ Claude\quad\codexicon\ GPT-6.3};
\node[dm=3.15cm, anchor=north west, minimum height=1.32cm] (pri) at ($(llm.north east)+(1.5mm,0)$)
  {\serversicon\ \textbf{Prior policies}, adapted: AlpaServe, MuxServe, M\'elange, EnerTune, WattGPU+};
\node[dm=3.15cm, anchor=north west, minimum height=0.6cm] (heu) at ($(llm.west |- pri.south)+(0,-1.5mm)$)
  {\rulesicon\ \textbf{Heuristics}: greedy, bin packing, per model + repair};
\node[dm=3.15cm, anchor=north west, minimum height=0.6cm] (opt) at ($(heu.north east)+(1.5mm,0)$)
  {\searchicon\ \textbf{Exact search}: the optimum over the list};
\draw[densely dashed, rounded corners=2pt, draw=black!60] ($(llm.north west)+(-1mm,1mm)$) coordinate (fnw) rectangle ($(opt.south east)+(1mm,-1mm)$) coordinate (fse);
\draw[arr] (brain.south) -- (brain.south |- fnw);

\node[lab] at (13.85,0) {(c) Task and judges};
\node[box=gray!6, text width=3.95cm, anchor=north west] (task) at (13.85,-0.45)
  {\textbf{Tenants}: model, demand, prompt length, TTFT and TPOT targets, 8-bit allowed.
   \textbf{Machine}: 1--6 GPUs of up to three types, one CPU socket.};
\node[box=yellow!12, text width=3.95cm, anchor=north west, below=2.2mm of task] (plan)
  {\textbf{Plan}: a configuration per engine; tenants sharing an engine; engines sharing a GPU; empty GPUs. Goal: least power,
   every target met.};
\draw[arr] (task) -- (plan);
\node[box=white, text width=3.95cm, anchor=north west, below=2.2mm of plan] (judge)
  {\textbf{Judge 1}: measured-table scorer vs.\ exact optimum\\
   \textbf{Judge 2}: plans compared with each other\\
   \textbf{Judge 3}: plans served on real GPUs\\
   \textbf{Cost}: decision time, tokens, dollars; profiling GPU-hours};
\draw[arr] (plan) -- (judge);
\draw[arr] ($(fse)!0.5!(fse |- fnw)$) to[out=0, in=180] (plan.west);
\end{tikzpicture}
\caption{Overview of \sys{}.
(a) Existing execution strategies and multi-model
placement approaches.
(b) Decision-makers and five levels of system knowledge.
(c) Deployment objectives, evaluation criteria,
and profiling and decision-making costs.}
\label{fig:overview}
\vspace{-10pt}
\end{figure*}


Mixture-of-Experts (MoE) models offer additional opportunities
for energy-efficient multi-tenant serving. Their large parameter
footprints and sparse expert activation~\cite{shazeer2017moe,mixtral,deepseekv2} have motivated diverse
execution strategies, including multi-GPU parallelism~\cite{shoeybi2019megatron,lepikhin2020gshard}, expert
offloading, CPU expert computation, and weight
quantization~\cite{xue2024moeinfinity,
kamahori2025fiddler,chen2025ktransformers,frantar2022gptq,
lin2023awq} (Fig.~\ref{fig:overview}a).
Although designed to optimize individual models, these strategies
enable flexible resource allocation across tenants. For example,
quantizing one model can free GPU memory for another, while
tenants requesting the same model can share an inference engine.
Deployment decisions thus extend beyond \emph{where} each model
executes to \emph{how} it executes and \emph{which resources}
it shares. Under resource constraints, one tenant's execution
configuration affects the feasible configurations of others,
creating opportunities for energy-efficient deployment while
expanding the design space.

Navigating this expanded design space requires jointly considering
hardware heterogeneity, execution strategies, and tenant requirements.
Existing multi-model serving and energy-aware placement systems
address related problems through specialized heuristics and
cost-driven optimization~\cite{li2023alpaserve,duan2024muxserve,
enertune2026,wattgpuplus2026}.
Recent studies explore LLM-based agents for job scheduling,
system policy design, and inference placement%
~\cite{jadhav2025hpcscheduling,adrs2025,glia2025,ecoxpu2026}.
Their potential to reason across diverse system characteristics
and constraints offers an alternative to predefined decision
rules, although their advantages over conventional approaches
are not guaranteed~\cite{dynaschedbench2026}.
We therefore ask \textit{how effectively conventional placement
approaches and LLM-based agents identify energy-efficient
deployments under resource constraints.}

Decision quality depends on both decision-making capabilities
and system knowledge. To our knowledge, the energy, latency,
and resource trade-offs of MoE execution strategies have not
been systematically characterized on heterogeneous workstations
while accounting for host CPU energy.
Empirical measurements can improve deployment decisions, but
comprehensive profiling becomes costly as the design space grows.
More sophisticated reasoning may compensate for limited system
knowledge at additional cost.
We also ask \textit{how much system knowledge different
decision-makers require, and at what profiling and
decision-making cost.}

We present \sys{}, which investigates energy-efficient
multi-tenant MoE deployment on resource-constrained
heterogeneous workstations. \sys{} characterizes execution
strategies across ten MoE models and one dense model, and
uses these measurements to evaluate conventional placement
approaches and LLM-based agents (Claude and GPT) across
580 deployment scenarios under five levels of system
knowledge, as illustrated in Fig.~\ref{fig:overview}(b).

Our contributions are as follows:

\begin{itemize}

\item \textbf{MoE execution trade-offs.}
Energy-oriented configuration selection reduces GPU decoding
energy per token by at least 10\% in 71\% of workloads,
with a median token latency increase of 6\% in these workloads.
CPU expert offloading yields no energy savings in the evaluated
configurations when including host energy.

\item \textbf{Energy-efficient multi-tenant deployment.}
Independent configuration selection fails to reach
a near-optimal deployment in 22\% of four- and
six-tenant scenarios without GPU sharing. GPU sharing reduces optimal power by at least 5\% in 36\%
of power-minimizing multi-tenant scenarios (up to 45\%).

\item \textbf{Decision quality and system knowledge.}

With limited system knowledge, LLM agents identify
near-optimal deployments in 50--68\% of scenarios,
compared with 39--58\% for exact search under estimated
costs and at most 50\% for heuristics. This advantage
primarily stems from fewer infeasible deployments.
With comprehensive measurements, agents achieve
79--84\%, compared with 74\% for the best heuristic.

\item \textbf{Profiling and decision-making costs.}
Agents require 17--81\,s and 0.5--17 US cents per decision,
while comprehensive profiling requires a median of
4.3 GPU-hours per scenario.

\end{itemize}
\section{Motivation and Background}
\label{sec:background}

\subsection{Energy and Performance Trade-offs in Multi-Tenant Deployment}
\label{sec:bg-why}

\begin{figure}[t]
    \centering
    \includegraphics[width=\columnwidth]{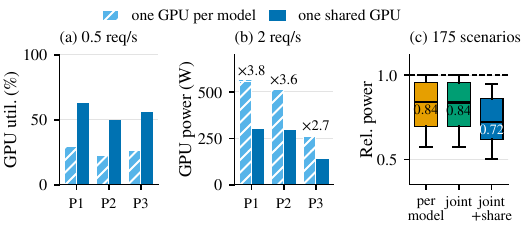}
    \vspace{-13pt}
    \caption{GPU-sharing trade-offs.
    (a) Measured utilization at 0.5 requests/s per model.
    (b) Measured power and TPOT slowdown at 2 requests/s
    per model. P1: OLMoE + gpt-oss-20b;
    P2: OLMoE + Granite-3B (both on A6000);
    P3: Granite-1B + OLMo2 (A4000).
    (c) Model-based power relative to dedicated GPUs
    with default configurations across 175 feasible
    scenarios. Boxes: quartiles; whiskers: 10th--90th
    percentiles.}
    \label{fig:sharing}
    \vspace{-14pt}
\end{figure}

\noindent\textbf{Performance benefits of concurrent execution.}
Concurrent execution improves aggregate throughput and eliminates
inter-model waiting~\cite{li2023alpaserve,duan2024muxserve,yu2025prism},
even with GPU sharing (Fig.~\ref{fig:mt}a), which at low request
rates raises GPU utilization from 18--34\% to 50--63\%
(Fig.~\ref{fig:sharing}a).
Across 49 three-model sets executing concurrently on three
smaller GPUs without sharing, median aggregate throughput
improves by 1.7$\times$ at the same batch size and 1.4$\times$
at the most efficient one.

\noindent\textbf{Energy and latency trade-offs of placement and sharing.}
Higher aggregate throughput does not necessarily reduce energy
consumption or individual model latency. Differences in GPU
performance and power make energy efficiency dependent on
model placement. Only three of the 12 non-sharing placements
consume less energy than sequential execution, by at most 6\%,
although all finish within 7.3--7.7 minutes
(Fig.~\ref{fig:mt}b).
Execution on smaller GPUs also increases TPOT by a median
of 1.2$\times$ at batch size 32.

GPU sharing can save energy by reducing the number of active
devices and associated idle power~\cite{barroso2007proportional}.
GPU idle power increases from 14--33\,W before model loading
to 32--82\,W with a resident inference engine
(Table~\ref{tab:gpuchar}).
Eight of the 18 sharing placements consume less energy than
sequential execution, four consuming less than all non-sharing
placements (Fig.~\ref{fig:mt}b).
However, sharing introduces execution interference%
~\cite{strati2024orion}: GPU power falls to 0.53--0.57$\times$
that of dedicated GPUs, but average TPOT increases by
2.7--3.8$\times$ (Fig.~\ref{fig:sharing}b).

Across 175 multi-tenant scenarios, configuration selection
without sharing reduces median deployment power to
0.84$\times$ the dedicated-GPU baseline, while joint
selection with sharing further reduces it to 0.72$\times$
(Fig.~\ref{fig:sharing}c).
These savings motivate joint selection of configurations,
placement, and sharing.

\subsection{MoE Execution Strategies on Limited Heterogeneous Resources}
\label{sec:bg-moe}

\begin{figure}[t]
    \centering
    \includegraphics[width=\columnwidth]{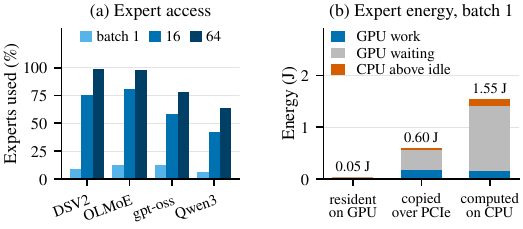}
    \vspace{-11pt}
    \caption{(a) Fraction of routed experts accessed per
    layer across batch sizes using WikiText prompts.
    (b) Energy of executing six routed experts in one
    DeepSeek-V2-Lite layer at batch size 1 on an RTX A6000.
    GPU energy (NVML) is divided into work above idle and
    waiting energy at the 98\,W idle power measured in
    this run.
    CPU energy (RAPL) is measured above idle.
    }
    \vspace{-18pt}
    \label{fig:experts}
\end{figure}

MoE transformers activate a subset of experts per
token~\cite{shazeer2017moe,lepikhin2020gshard,
fedus2022switch,mixtral}, sometimes alongside shared
experts~\cite{dai2024deepseekmoe,deepseekv2}.
Sparse activation reduces computation relative to model
capacity, but larger batches access more distinct experts.
DeepSeek-V2-Lite accesses 6, 48, and 63 of its 64 routed
experts per layer at batch sizes 1, 16, and 64, respectively
(Fig.~\ref{fig:experts}a).
Memory requirements also depend on the KV-cache footprint,
which varies with batch size, context length, and attention
mechanism~\cite{deepseekv2,ainslie2023gqa}.

\noindent\textbf{Execution flexibility.}
\label{sec:bg-options}
Execution strategies distribute computation and memory across
heterogeneous devices (Fig.~\ref{fig:overview}a).
Frameworks such as vLLM~\cite{kwon2023vllm} support tensor
(TP)~\cite{shoeybi2019megatron}, expert
(EP)~\cite{lepikhin2020gshard}, and pipeline
(PP) parallelism~\cite{huang2018gpipe}.
Experts can be transferred from host memory on demand%
~\cite{xue2024moeinfinity} or executed on the CPU%
~\cite{kamahori2025fiddler,chen2025ktransformers,
llamacpp,daop,cpugpucollab}.
Attention computation and KV-cache storage can also be
offloaded~\cite{cao2025moelightning}, while weight
quantization reduces memory requirements at a potential
accuracy cost~\cite{micikevicius2022fp8,frantar2022gptq,
lin2023awq}.

Under resource constraints, quantization and offloading can
free GPU memory for other models, whereas larger batches
and longer contexts increase memory demand.
Tenants requesting the same model can share weights and
continuously batch requests within one
engine~\cite{yu2022orca}.

\noindent\textbf{Energy implications of heterogeneous execution.}
\label{sec:bg-energy}
Execution strategies differ in latency and power%
~\cite{stojkovic2024greener,fernandez2025energy,
wilkins2024offline}. Activating additional devices through
multi-GPU execution or host offloading can increase energy
without proportional performance gains, as GPUs draw power
while awaiting communication, transfers, or CPU computation.
For six routed experts in one DeepSeek-V2-Lite layer at
batch size 1, waiting accounts for 69\% and 89\% of GPU
energy with host transfers and CPU execution, respectively
(Fig.~\ref{fig:experts}b).

\subsection{Deployment Decision-Making and System Knowledge}
\label{sec:bg-gap}


\noindent\textbf{Conventional deployment strategies.}
Heterogeneous MoE systems primarily optimize individual
model performance~\cite{xue2024moeinfinity,
kamahori2025fiddler,chen2025ktransformers,zhong2025hybrimoe,
daop,cpugpucollab}.
Multi-model serving systems AlpaServe~\cite{li2023alpaserve}
and MuxServe~\cite{duan2024muxserve} employ specialized
placement and sharing policies, while
EnerTune~\cite{enertune2026} and
WattGPU+~\cite{wattgpuplus2026} incorporate energy
into GPU placement.
Extending these approaches to heterogeneous MoE execution
requires accounting for interactions between execution
strategies, available resources, and tenant requirements.
Heuristics simplify search through predefined rules, whereas
exact optimization relies on accurate cost and constraint
models.

\noindent\textbf{LLM-based deployment decision-making.}
LLM-based reasoning has been explored for job
scheduling~\cite{jadhav2025hpcscheduling}, system policy
design~\cite{adrs2025,glia2025}, and inference
placement~\cite{ecoxpu2026}.
Unlike predefined heuristics, agents can potentially combine
hardware specifications, workload characteristics, partial
measurements, and pretrained knowledge to reason about
deployment alternatives.
However, agents do not consistently outperform conventional
approaches~\cite{dynaschedbench2026} and incur reasoning
time and monetary costs.

\noindent\textbf{System knowledge and profiling costs.}
Prior energy studies examine MoE versus dense
models~\cite{edgemoe2606}, expert storage~\cite{kyung2025ssd},
batch-aware routing~\cite{pina2026sharing}, and model and
hardware variations~\cite{moeenergy2610,mlenergy}.
However, the relative energy efficiency of heterogeneous
execution strategies remains insufficiently characterized,
particularly when including host energy.

Energy and performance models are typically evaluated through
prediction accuracy~\cite{wattgpu2026,wattgpuplus2026},
which does not necessarily reflect deployment decision quality.
Under tight resource and latency constraints, small estimation
errors can invalidate configurations or alter deployment
rankings. Comprehensive profiling can reduce this uncertainty
but incurs substantial overhead.
Decision-maker effectiveness thus depends on both reasoning
capability and the amount and cost of required system knowledge.
\section{Methodology}
\label{sec:method}

\subsection{Experimental Setup and Measurements}
\label{sec:method-models}
\label{sec:method-sw}

\noindent\textbf{Platforms.}
We evaluate ten MoE models and one dense baseline
(Table~\ref{tab:models}) on the GPUs listed in
Table~\ref{tab:gpuchar}. Models use BF16 unless otherwise
specified, with gpt-oss-20b retaining its native MXFP4
experts. Multi-GPU execution uses PCIe~4.0, while
deployments combining GPU types are modeled from
measurements on separate servers.
We use vLLM~\cite{kwon2023vllm} 0.31.0 with CUDA graphs
and chunked prefill for GPU execution, and
llama.cpp~\cite{llamacpp} on an AMD EPYC 7302 socket
for CPU and CPU--GPU execution.

\begin{table}[t]
    \centering\scriptsize
    \caption{Evaluated models and their architectural
    characteristics. Parameter counts are in billions.}
    \label{tab:models}
    \scriptsize
    \setlength{\tabcolsep}{3pt}
    \begin{tabular}{@{}lccc@{}}
        \toprule
        Model & Parameters & Experts & Attn. \\
              & Total/Active & Total/Top-$k$ & \\
        \midrule
        OLMoE~\cite{muennighoff2024olmoe}
            & 6.9/1.3   & 64/8  & MHA \\
        DeepSeek-V2-Lite~\cite{deepseekv2}
            & 15.7/2.4  & 64/6  & MLA \\
        Moonlight-16B~\cite{moonlight}
            & 16.0/3.0  & 64/6  & MLA \\
        Qwen3-30B~\cite{qwen3}
            & 30.5/3.3  & 128/8 & GQA \\
        Qwen1.5-MoE~\cite{qwen15moe}
            & 14.3/2.7  & 60/4  & MHA \\
        ERNIE-4.5-21B~\cite{ernie45}
            & 21.8/3.0  & 64/6  & GQA \\
        Mixtral-8x7B~\cite{mixtral}
            & 46.7/12.9 & 8/2   & GQA \\
        gpt-oss-20b~\cite{gptoss}
            & 20.9/3.6  & 32/4  & GQA \\
        Granite-3B~\cite{granite31}
            & 3.3/0.8   & 40/8  & GQA \\
        Granite-1B~\cite{granite31}
            & 1.3/0.4   & 32/8  & GQA \\
        \midrule
        OLMo-2-1B (dense)~\cite{olmo2}
            & 1.5/1.5   & --    & MHA \\
        \bottomrule
    \end{tabular}
    \vspace{-10pt}
\end{table}
\begin{table}[t]
    \centering\scriptsize
    \caption{GPU specifications, decode power, fraction of
    decode time at the power limit, and idle power before
    and after model loading. Decode measurements correspond
    to batch sizes 1 $\rightarrow$ 64, with medians across
    models using 512-token prompts.}
    \label{tab:gpuchar}
    \scriptsize
    \setlength{\tabcolsep}{2pt}
    \begin{tabular}{@{}lrrrrr@{}}
        \toprule
        GPU & Mem. & Limit & Decode & At limit & Idle (W) \\
            & (GB) & (W) & (W) & (\%) & Empty/Loaded \\
        \midrule
        RTX A6000 & 48 & 300 & 288--297 & 78--100  & 33/82 \\
        RTX A5000 & 24 & 230 & 221--227 & 100 & 25/64 \\
        RTX A4000 & 16 & 140 & 140 & 100 & 17/41 \\
        RTX 3070  &  8 & 220 & 174--217 & 16--100  & 14/32 \\
        RTX 3090$^\ast$ & 24 & 350 & 331--348 & 83--100 & -- \\
        \bottomrule
        \multicolumn{6}{@{}l}{$^\ast$Evaluated on five models
        that fit on one GPU.}
    \end{tabular}
    \vspace{-14pt}
\end{table}

\noindent\textbf{Workloads and measurements.}
\label{sec:method-workload}
\label{sec:method-measure}
A \emph{workload} specifies the model, prompt length,
and batch size, while a \emph{configuration} specifies
the hardware and execution strategy.
We use prompts of 512 and 2,048 tokens from
WikiText-2~\cite{merity2016wikitext}, batch sizes of
1--128 (1, 4, 16, and 64 for CPU and multi-GPU
configurations), and greedy decoding of 128 output tokens.
We repeat each measurement five times using fresh
prompts and measurement windows of at least 3\,s.
We report median values, with a median relative spread
of 0.5\% in execution time and 1.9\% in energy.
For a batch of $B$ requests, we approximate TTFT using
the time to generate one token per request. We obtain
TPOT and decoding energy per token by subtracting the
time and energy of this run from those of an $L$-token
run and normalizing by $L-1$ and $B(L-1)$, respectively.

GPU energy is measured using board-level counters through
Zeus~\cite{you2023zeus} and CPU energy through RAPL.
On shared CPU sockets, we attribute to inference the idle
power of its allocated cores and their share of above-idle
socket power~\cite{kepler}. We exclude DRAM energy, which
favors CPU execution.

\noindent\textbf{Multi-tenant scenarios.}
\label{sec:method-scen}
A seeded generator, fixed before evaluating any decision-maker,
produces 580 feasible scenarios with 1--6 GPUs of up to
three types, one CPU socket, and 1--8 tenants requesting
1--3 distinct models. Each tenant specifies its model,
prompt length, demand (1--100\% of peak model throughput),
latency targets, and acceptance of 8-bit weights.
Latency targets follow three classes: interactive
(50\,ms TPOT, 1\,s TTFT), normal (100\,ms, 3\,s),
and relaxed (250\,ms, 10\,s).
From the 580 scenarios, 494 minimize power subject to
tenant latency targets, including 404 multi-tenant
scenarios. At fixed demand, minimizing power also
minimizes energy per token. The remaining 86 scenarios
minimize latency or modify the demand of an existing
deployment.

\subsection{Decision-Makers and System Knowledge}
\label{sec:method-deciders}

All decision-makers receive the same candidate configurations,
including those that exceed memory capacity or have not been
measured, so the candidate list does not reveal feasibility.
\sys{} defines five levels of system knowledge
(Table~\ref{tab:info}),
from specifications (L0) to configuration measurements (L3).
Each decision-maker retains its strategy across levels.

Following workload-based energy modeling%
~\cite{wilkins2024offline}, the L1 and L2 decoding energy
model combines energy per GB read with a fixed per-step
cost, fitting our measurements with $R^2$ of 0.98--0.997.
L1 transfers calibrated estimates from other hardware,
whereas L2 calibrates them on the target GPUs.

Model and GPU identities are provided at every level,
allowing LLM agents to draw on pretrained knowledge beyond
the supplied information. Sections~\ref{sec:find-info}
and~\ref{sec:find-ablation} examine this asymmetry through
cross-level comparisons and anonymized agent prompts.

\begin{table}[t]
\centering\scriptsize
\caption{Levels of system knowledge. Every level includes the GPU and CPU specifications and the model cards, with GPU and model names.}
\label{tab:info}
\begin{tabular}{@{}p{1.6cm}p{6.3cm}@{}}
\toprule
Level & Additional knowledge \\ \midrule
L0 weak & None: decoding time from bytes read at peak bandwidth; power limit while busy; idle power unknown. \\
L0 strong & Generic assumptions: 70\% of peak bandwidth, 40\% of peak tensor throughput in prefill, idle power at
  25\% (loaded) and 10\% (empty) of the power limit. \\
L1 transfer & Energy per byte, per-step cost, achieved bandwidth and idle power fitted on other GPUs and models, scaled
  by power limit and bandwidth; expert routing share; cost factors of non-default configurations. \\
L2 calibrated & The L1 formulas with coefficients and idle power measured on the scenario's GPUs. \\
L3 measured & Measured latency, energy, and memory
requirements of profiled configurations, along with
identified loading failures.\\
\bottomrule
\end{tabular}
\vspace{-10pt}
\end{table}

\noindent\textbf{Conventional approaches.}
\emph{Rules of thumb} select placements based on GPU speed,
power limits, or memory capacity.
\emph{Energy-aware heuristics} use greedy placement, bin
packing, or independent model optimization with conflict
resolution.
\emph{Adapted prior policies} follow
AlpaServe~\cite{li2023alpaserve},
MuxServe~\cite{duan2024muxserve}, and
M\'elange~\cite{griggs2024melange} (L3),
WattGPU+~\cite{wattgpuplus2026} (L1, L3), and
EnerTune~\cite{enertune2026} (L2, L3), retaining their
GPU-only scope.
\emph{Exact search} uses branch-and-bound optimization
to find the best deployment under the available information.
Energy-aware heuristics, adapted energy-aware policies,
and exact search are evaluated with and without GPU sharing.

\noindent\textbf{LLM-based agents.}
We evaluate Claude Haiku~5.5, Sonnet~5.5, and Opus~5.5 through Claude Code~2.1,
and GPT-6.3-astra through the Codex CLI,
all with high reasoning effort. Each decision is generated through one successful CLI
invocation using a common prompt containing the scenario,
candidate configurations, available knowledge, and feasibility
rules.\footnote{The prompt template and scenario generator
will be released upon acceptance.}
Agents run without tools, web access, or conversation
history, and responses are constrained to a JSON schema
listing only the candidate configurations.
Schema-validation retries occur within an invocation;
failed invocations are rerun.
We record decision time, token consumption (including
reasoning tokens), and API cost.
Confidence intervals capture variation across scenarios;
two additional runs of Opus, Sonnet, and GPT-6.3 at L0 weak
and L3 assess run-to-run
variability separately (Section~\ref{sec:find-ablation}).

\begin{figure*}[t]
    \centering
    \includegraphics[width=\textwidth]{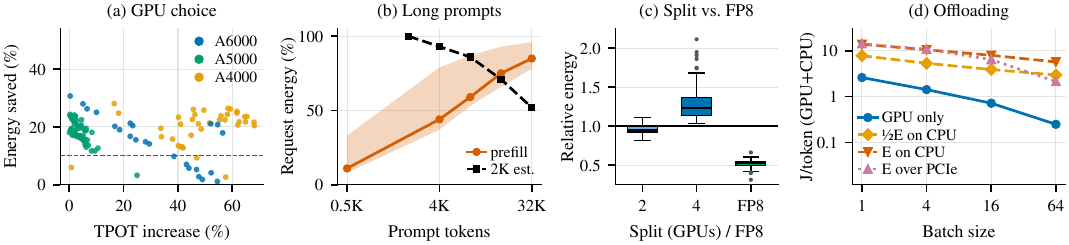}
    \vspace{-16pt}
    \caption{Energy characterization of individual MoE models.
    (a) GPU decoding energy savings per token versus TPOT
    increase relative to the fastest configuration, colored
    by the lowest-energy GPU.
    (b) Prefill share of request GPU energy at batch size 8
    (median and range across models and GPUs), and the
    fraction of measured energy captured by extrapolating
    from 2,048-token measurements (median).
    (c) GPU energy per token of splitting a model across two
    or four smaller GPUs, and of FP8 execution on half as
    many GPUs, relative to BF16 on fewer, larger GPUs.
    (d) GPU and CPU energy per token of expert offloading
    for DeepSeek-V2-Lite on an A6000: experts transferred
    over PCIe or executed on the EPYC 7302 (half or all).}
    \label{fig:char}
    \vspace{-10pt}
\end{figure*}
\subsection{Deployment Evaluation}
\label{sec:method-judges}
\label{sec:method-scorer}

\noindent\textbf{Analytical deployment model.}
A deployment plan assigns tenants to inference engines
and each engine to an execution configuration.
Tenants requesting the same model may share an engine,
two single-GPU engines may share a GPU through time
slicing, and at most one engine may use the CPU.
An analytical model without fitted parameters predicts
deployment power and latency from configuration measurements,
applying Little's law to continuous batching and accounting
for prefill, decoding, and idle power, including that of
unused GPUs.
Power covers the GPUs and the host energy attributed to
decoding, which is missing for about a third of GPU-only
measurements (all on the RTX 3070);
Section~\ref{sec:find-ablation} tests this choice.

A deployment is feasible if it satisfies all tenant latency
targets at the median, maintains GPU load (demand over capacity
at the maximum batch size) below 85\%, and fits within
90\% of GPU memory.

\noindent\textbf{Evaluation criteria.}
We evaluate deployment decisions using three complementary
judges.

\emph{Judge~1} evaluates each plan using L3 measurements
against the reference optimum obtained through exact search
with GPU sharing. A plan is \emph{near-optimal} if it is
feasible and its objective value is within 5\% of the
reference optimum. Infeasible plans, plans leaving tenants
unassigned, and those using unmeasured configurations
count as failures.

\emph{Judge~2} compares the power consumption of proposed
feasible plans directly, without requiring a reference
optimum.

\emph{Judge~3} validates analytical predictions through
online execution using vLLM under Poisson arrivals.
We randomly select one scenario per scenario type among
those supported by the serving harness and fix predictions
before execution.

\begin{figure}[t]
    \centering
    \includegraphics[width=0.9\columnwidth]{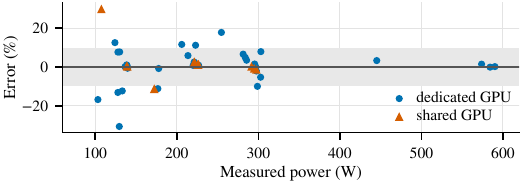}
    \vspace{-14pt}
    \caption{Power prediction error (predicted minus measured) of 46 engine deployments underlying 169 plans
    (vLLM, Poisson arrivals, 120--306\,s).
    Shaded region: $\pm$10\%.}
    \vspace{-17pt}
    \label{fig:served}
\end{figure}

\noindent\textbf{Validation of the analytical model.}
\label{sec:find-valid}
We validate 169 plans across 12 scenarios by serving their 46
distinct GPU-only engine deployments, excluding eight
plans requiring an unavailable RTX 3070.
Fig.~\ref{fig:served} shows that 35 of the 46 deployments
have power prediction errors within 10\%, with a median
error of 2.3\% (90th percentile: 13\%).
The median TPOT error is 5.4\%, and predicted feasibility
agrees with serving outcomes in 93\% of plans.
TTFT is overestimated by a median of 0.08\,s (96\%), but
its targets are judged correctly for 107 of 110 tenants.
More importantly, measured power preserves the predicted
ordering of all 18 pairs of feasible plans whose predicted power differs by more than 5\%.
CPU and offloading configurations were not served, and the
largest power error is 31\%.

\section{Characterization of MoE Execution Strategies}
\label{sec:char}
\label{sec:char-mech}

The energy of LLM inference has been characterized across
models, GPUs, and optimizations~\cite{samsi2023words,
wilkins2024offline,stojkovic2024greener,fernandez2025energy,
mlenergy,wattcounts2026}, including MoE models on consumer
and edge hardware~\cite{edgemoe2606,moeenergy2610}. We measure the
execution strategies of Fig.~\ref{fig:overview}a on
workstation GPUs and a host CPU. These measurements form the
configuration table that Sections~\ref{sec:choose}
and~\ref{sec:choose-agent} use (L3) and calibrate the L1 and
L2 estimates (Table~\ref{tab:info}). We report the effects that shape deployment decisions, using GPU energy in
Section~\ref{sec:char-gpu} and adding host energy in Section~\ref{sec:char-offload}.

\subsection{GPU Selection, Splitting, and Quantization}
\label{sec:char-gpu}
\label{sec:char-split}

\noindent\textbf{GPU selection.}
As reported for datacenter and heterogeneous
GPUs~\cite{wilkins2024offline,mlenergy,wattcounts2026}, the
fastest configuration is often not the lowest-energy one.
On our workstation GPUs, the two differ in 79\% of the 150
workloads (Fig.~\ref{fig:char}a). Selecting the
lowest-energy configuration reduces GPU decoding energy per
token by a median of 19\% at a median TPOT increase of 9\%;
in 71\% of workloads, it saves at least 10\% at a median
TPOT increase of 6\%. Because decoding is
memory-bound~\cite{patel2024splitwise,zhong2024distserve} and
runs near the power limit (Table~\ref{tab:gpuchar}), the
A6000 matches the A5000's latency on small models but uses
30--36\% more energy per token. Faster configurations use
less energy in 95--99\% of comparisons on the same GPU type
but in only 35--49\% across types. Choosing among GPU types
is therefore the main energy--latency trade-off that
deployment decisions face.

\label{sec:char-workload}
\noindent\textbf{Long prompts.}
Prefill becomes dominant as prompts grow~\cite{patel2024splitwise,
zhong2024distserve,stojkovic2025dynamollm,fernandez2025energy}:
it accounts for 66--96\% of request GPU energy at 16K--32K
tokens (Fig.~\ref{fig:char}b), so extrapolating from
2,048-token measurements captures only 52\% of the energy at
32K tokens. We therefore measure long-prompt configurations
directly for the long-context scenarios
(Section~\ref{sec:find-llm}).

\noindent\textbf{Model splitting.}
Model parallelism trades energy for
latency~\cite{fernandez2025energy,stojkovic2025dynamollm}.
Splitting a model across four smaller GPUs uses 1.0--2.1$\times$
the energy per token of fewer, larger GPUs (median
1.2$\times$), whereas two A5000s or A4000s roughly match one
A6000 (0.82--1.11$\times$, Fig.~\ref{fig:char}c).
With per-layer all-reduce~\cite{shoeybi2019megatron}, four
A5000s running Qwen3-30B-A3B use only 25--37\% of their
aggregate memory bandwidth while drawing 83--92\% of their
power limits. The candidate lists include tensor, expert, and
pipeline parallel variants; the choice among them changes
energy per token by up to 26\%.

\noindent\textbf{Quantization.}
\label{sec:char-quant}
As expected from reduced weight
traffic~\cite{micikevicius2022fp8}, FP8 execution on half as
many GPUs uses a median of 0.48--0.57$\times$ the energy of
BF16 across four models, at 0.89--1.10$\times$ the latency,
provided the KV cache still fits (Fig.~\ref{fig:char}c).
Consistent with prior
evaluations~\cite{frantar2022gptq,lin2023awq}, 8-bit weights
change MMLU accuracy by at most 0.4 percentage points across
four models, whereas 4-bit weights reduce Qwen3 GSM8K accuracy
by six points. Scenarios therefore offer 8-bit configurations
only to tenants that accept reduced precision.

\subsection{CPU Execution and Expert Offloading}
\label{sec:char-offload}

Offloading systems keep experts in host memory to run models
that exceed GPU memory, and report latency or
throughput~\cite{eliseev2023fast,xue2024moeinfinity,
kamahori2025fiddler,chen2025ktransformers}; offloading to SSDs
has been shown to cost energy~\cite{kyung2025ssd}. We add the
host CPU's energy.
Transferring experts to the GPU on demand (vLLM,
MoE-Infinity~\cite{xue2024moeinfinity}) becomes more expensive
as larger batches access more experts
(Fig.~\ref{fig:experts}a): it uses 3.4--52$\times$ the energy
of the best GPU-only configuration, about half of the excess
being idle power during transfers (Fig.~\ref{fig:char}d).
Executing experts on the CPU (llama.cpp~\cite{llamacpp},
KTransformers~\cite{chen2025ktransformers}) avoids the
transfers. At batch size 4, executing half of the experts on the
CPU reduces energy consumption by approximately 50\%
relative to on-demand transfers. CPU computation becomes
a bottleneck at larger batch sizes. Across three models
at batch size 64, executing half or all experts on the
CPU consumes 11--12$\times$ and 18--23$\times$ the
energy of the best GPU-only configuration, respectively. Hybrid decoding is less
efficient than either device alone, because the GPU draws
113--187\,W while it waits for the CPU. We also evaluate released offloading implementations
on DeepSeek-V2-Lite using one A4000. At batch size 1,
combined GPU and CPU energy per token ranges from
1.4$\times$ for llama.cpp to 26$\times$ for
MoE-Infinity relative to the best GPU-only configuration.

\noindent\textbf{Host energy accounting.}
Allocated host cores account for 14--20\% of energy per token
even in GPU-only configurations. Counting GPU energy alone,
CPU-only execution appears the most efficient in 9 of 12
cases, all at batch sizes 1--16; with host energy, GPU-only
execution is the most efficient in every case, and expert
offloading uses 2.0--6.6$\times$ its energy even at batch
size 1 (all in llama.cpp). The ranking would change only if the attributed CPU
energy were overestimated by a factor of 1.6 or more.
CPU execution therefore serves to fit models into limited GPU
memory rather than to save energy, a role that
Section~\ref{sec:choose} quantifies for multi-tenant
deployment.

\keyfinding{Host energy}{
Including host energy changes the relative efficiency
of CPU and GPU execution. Expert offloading enables
deployment under GPU memory constraints but consumes
more energy than GPU-only execution in every evaluated
case.}

\section{Characterization of Multi-Tenant Deployment}
\label{sec:choose}

We use exact search over measured configurations across 580
scenarios to characterize optimal multi-tenant deployments,
which also serve as the reference for Judge~1.

\subsection{Joint versus Independent Selection}
\label{sec:choose-day}
\label{sec:choose-load}

\noindent\textbf{Resource contention.}
Independent selection optimizes each tenant's configuration
separately, resolving GPU conflicts by moving subsequent
tenants to their next-best feasible configuration (repair).
Joint selection instead optimizes all configurations
simultaneously.

\begin{figure}[t]
    \centering
    \includegraphics[width=0.9\columnwidth]{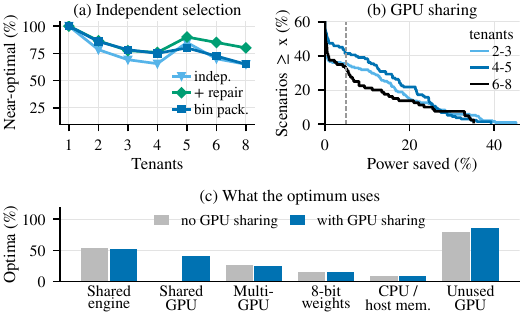}
     \vspace{-9pt}
    \caption{Multi-tenant deployment optima under full
    system knowledge.
    (a) Near-optimal rates of independent selection with
    and without repair, and energy bin packing, by tenant
    count (580 scenarios, without GPU sharing).
    (b) Power savings from GPU sharing relative to the
    optimum without sharing (404 power-minimizing
    multi-tenant scenarios; dashed line: 5\%).
    (c) Features of optimal deployments without and with GPU
    sharing (the same 494 power-minimizing scenarios).}
    \label{fig:joint}
     \vspace{-14pt}
\end{figure}

Fig.~\ref{fig:joint}a compares these approaches without
GPU sharing. Although independent selection is near-optimal
in every single-tenant scenario, its near-optimal rate
drops to 76--90\% with two to eight tenants, failing to
reach a near-optimal deployment in 22\% of the 156 four-
and six-tenant scenarios.
Without repair, 22\% of multi-tenant deployments are
infeasible, with 17\% requesting more GPUs than available.

\noindent\textbf{Execution flexibility.}
Joint optimization can exploit configurations that are
suboptimal for individual tenants but benefit the overall
deployment. Fig.~\ref{fig:joint}c shows that, without
GPU sharing, 53\% of optimal deployments serve multiple
tenants through a shared engine, 27\% use multi-GPU
parallelism, 15\% use 8-bit weights, and 9\% use the CPU
or host memory for model or expert execution or storage.
Moreover, 79\% leave at least one GPU unused.

Execution flexibility is particularly important under
memory constraints. Among the 60 evaluated scenarios in
which a model does not fit in the available GPUs in BF16,
GPU-only policies reach the optimum in at most 38\% of
cases. CPU offloading therefore enables deployments that
would otherwise be infeasible under GPU memory
constraints, despite its higher per-model energy cost (Section~\ref{sec:char-offload}).

\subsection{Engine and GPU Sharing}
\label{sec:choose-share}

\noindent\textbf{Engine sharing.}
To quantify the benefits of consolidation, we use isolated
serving, with one machine per tenant, as a no-sharing
baseline. Across 404 power-minimizing multi-tenant scenarios,
the joint optimum without GPU sharing reduces median power
to 0.54$\times$ the baseline (0.33$\times$ with eight
tenants). Even when accounting only for active GPUs,
median power remains at 0.74$\times$ the baseline,
reflecting the benefits of consolidation beyond reducing
idle devices, including weight sharing and continuous batching.

\noindent\textbf{GPU sharing.}
Sharing GPUs across engines further reduces deployment
power by consolidating execution onto fewer devices
(Section~\ref{sec:bg-why}).
Fig.~\ref{fig:joint}b shows that allowing GPU sharing
reduces optimal power by at least 5\% in 36\% of the 404
scenarios and by at least 20\% in 16\%, with savings
reaching 45\%.

The benefits of sharing depend on resource availability.
Savings of at least 5\% occur most frequently with four
or five tenants (41\% of scenarios) and least frequently
with six to eight tenants (31\%), where memory constraints
limit engine co-location.
Optimal deployments exploit GPU sharing in 51\% of the
404 scenarios. Among these deployments, sharing reduces
GPU usage from 2.5 to 1.8 while increasing the fraction
of time active GPUs are busy from 80\% to 88\%. Busy time
includes partially filled batches, so it can exceed the 85\% load limit.

With sharing, 86\% of optima leave a GPU unused (79\% without),
while multi-GPU use barely changes (25\% versus 27\%; Fig.~\ref{fig:joint}c).

\keyfinding{Multi-tenancy}{
Independent selection fails to reach near-optimal
deployments in 22\% of four- and six-tenant scenarios.
Joint optimization exploits execution flexibility and
resource sharing, with GPU sharing reducing optimal
power by at least 5\% in 36\% of power-minimizing
multi-tenant scenarios.}

\section{Deployment Decisions under Varying System Knowledge}
\label{sec:choose-agent}

We compare conventional approaches and LLM agents against
the optima of Section~\ref{sec:choose} across levels of
system knowledge.
Unless otherwise noted, results cover the 494 power-minimizing
scenarios, and statistical significance refers to 95\% paired
bootstrap confidence intervals across scenarios.

\subsection{Decision Quality and System Knowledge}
\label{sec:find-compare}
\label{sec:find-llm}
\label{sec:find-prior}
\label{sec:find-info}
\label{sec:find-examples}

\begin{figure}[t]
    \centering
    \includegraphics[width=0.9\columnwidth]{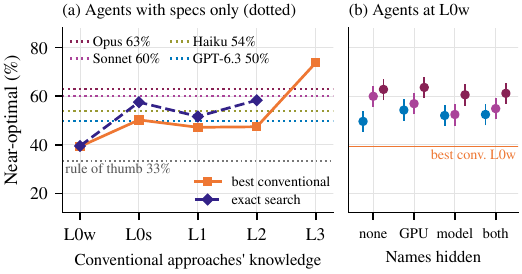}
    \vspace{-11pt}
    \caption{Near-optimal rates across levels of system
    knowledge (494 scenarios).
    (a) Best heuristic or adapted policy and exact search
    at each level. Dotted lines represent individual agents
    with specifications alone (L0 weak) and the best rule of thumb. Exact search with GPU sharing defines
    the reference optimum at L3 and is not shown.
    (b) Agents at L0 weak with GPU names, model names,
    or both anonymized (colors as in (a)).
    Error bars denote 95\% bootstrap confidence intervals.}
    \label{fig:crosslevel}
    \vspace{-14pt}
\end{figure}

Conventional approaches rely heavily on configuration
measurements to identify near-optimal deployments.
As Fig.~\ref{fig:crosslevel}a shows, even the best rule
of thumb succeeds in only a third of the scenarios.
The throughput-oriented MuxServe- and AlpaServe-inspired
policies perform similarly poorly, reaching 23\% and 11\%,
respectively. Energy-aware heuristics, adapted policies,
and exact search improve upon these results, reaching
47--58\% with additional estimates. Full measurements
further improve the best heuristic to 74\%.

\noindent\textbf{Decisions with limited knowledge.}
LLM agents are less dependent on configuration estimates.
With specifications alone, their near-optimal rates range
from 50\% to 63\%, compared with 39\% for both the best
heuristic and exact search. Even when conventional
approaches receive additional estimates, Sonnet and Opus
operating at L0 weak outperform the best heuristic or
adapted policy by 10--16 percentage points and match or
exceed exact search. Haiku and GPT-6.3 perform comparably
to the heuristics given this additional information.

Providing estimates to the agents yields relatively small
improvements, with near-optimal rates remaining within
60--68\% from L0 strong to L2. Nevertheless, Sonnet and
Opus outperform the best heuristic or adapted policy
by 14--20 percentage points and exact search by 6--13
points. Haiku and GPT-6.3 also significantly outperform
the best heuristic or adapted policy at each of these
levels.

\noindent\textbf{Decisions with full measurements.}
Access to full configuration measurements narrows the
gap between the approaches. At L3, the agents achieve
near-optimal rates of 79--84\%, compared with 74\% for
the best heuristic. The improvements remain statistically
significant for Sonnet, Opus, and GPT-6.3, with the latter
achieving the largest gain of ten percentage points.
Importantly, no agent operating below L3 matches the
best heuristic with full measurements.
With full measurements, exact search itself is preferable.

\begin{figure*}[t]
    \centering
    \includegraphics[width=0.98\textwidth]{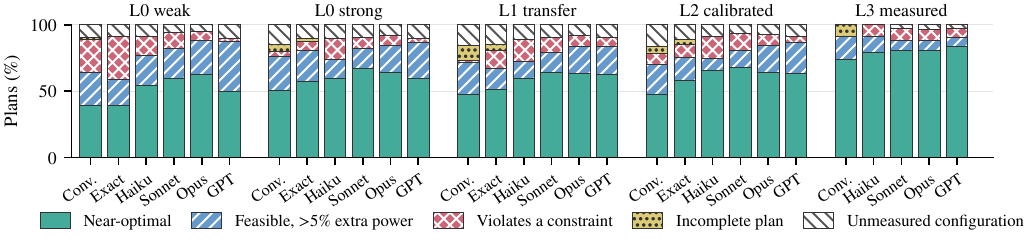}
    \vspace{-10pt}
    \caption{Deployment outcomes across levels of system knowledge
    (494 power-minimizing scenarios).
    Conv.: best heuristic or adapted policy at each level.
    Exact: exact search with GPU sharing, defining the
    reference optimum at L3.
    Incomplete: at least one tenant has no assigned engine.}
    \label{fig:outcomes}
    \vspace{-5pt}
\end{figure*}

\noindent\textbf{Deployment failure modes.}
The agents achieve higher near-optimal rates primarily
by avoiding deployment failures rather than consistently
finding lower-power feasible configurations.
Fig.~\ref{fig:outcomes} shows that, below L3, constraint
violations, incomplete plans, and unmeasured configurations
account for 19--42\% of conventional plans, compared
with 12--28\% of agent plans. Feasible but suboptimal plans are similarly common
(16--26\% versus 9--27\%), except for GPT-6.3 at
L0 weak (38\%). The agents also differ in how they balance power
and feasibility: below L3, GPT-6.3 and Opus
violate constraints in only 2--6\% and 7--8\% of scenarios,
whereas Haiku and Sonnet select lower-power
configurations with more violations (9--17\%).

Even with full measurements, the approaches exhibit
different limitations. Sequential placement prevents
the best heuristic from assigning all tenants in 9\%
of scenarios, while agents violate constraints in
7--9\%, mostly TTFT targets.

\noindent\textbf{Estimation accuracy and decision quality.}
Accurate power estimates alone do not ensure feasible
deployments. Despite a median power prediction error
of only 3.4\%, calibrated estimates (L2) accept 16\%
of configurations that violate constraints and reject
a model's best configuration in 10\% of cases.
Exact search amplifies these errors by favoring overly
optimistic estimates, a phenomenon known as the optimizer's
curse~\cite{smith2006curse}. With specifications alone,
approximately a third of its plans violate constraints
(Fig.~\ref{fig:outcomes}). Transferred estimates (L1) do not consistently improve on generic ones.

Underestimated loads make infeasible configurations look
efficient. In scenario M4-27, L2 estimates predict
a load of 7\% for CPU expert offloading in DeepSeek-V2-Lite,
far below the 442\% derived from measurements.
Exact search and the heuristics therefore select an
infeasible deployment, whereas Opus, given the same
estimates, keeps the model on the A6000 and identifies
the optimum.

Overestimated loads instead rule out efficient
configurations. In scenario M2-24, two
models can share an A4000 at a measurement-based load
of 48\%, but their estimated loads of 89--94\% exceed
the 85\% feasibility threshold. Consequently, exact
search, Opus, and GPT-6.3 select an A5000 from L0 strong
to L2, consuming 39\% more power than necessary.

Safety margins do not fix both errors: tightening load and
latency limits by 10--50\% lowers the rate of exact search from 49\% (see
Section~\ref{sec:find-budget}) to as low as 35\% at L2. 

\keyfinding{Decision quality and system knowledge}{
LLM agents outperform conventional approaches under
incomplete system knowledge, primarily by avoiding
deployment failures. Accurate power estimates alone
do not ensure feasible decisions, and full measurements
remain more beneficial than additional estimates.}

\subsection{Decision-Making and Profiling Costs}
\label{sec:find-cost}
\label{sec:find-budget}

\begin{figure}[t]
    \centering
    \includegraphics[width=0.9\columnwidth]{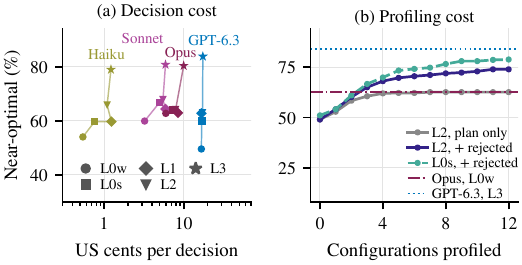}
    \vspace{-11pt}
    \caption{Decision-making and profiling costs across
    494 power-minimizing scenarios.
    (a) Mean API cost per decision versus near-optimal
    rate (GPT-6.3 at
    \$8/\$40 per million input/output tokens).
    (b) Near-optimal rate under simulated incremental
    profiling from L2 or L0 strong estimates.
    Profiling the first four configurations takes a median of
    1.7 GPU-hours.
    Lines: Opus (L0 weak), GPT-6.3 (L3).}
    \label{fig:cost}
    \vspace{-14pt}
\end{figure}

\noindent\textbf{Decision-making overhead.}
Heuristics and adapted policies make decisions in
milliseconds, while exact search requires a median of
at most 0.3\,s, reaching eight minutes for one eight-tenant
scenario with GPU sharing. Claude agents take a median
of 17--81\,s at estimated costs of 0.5--10 US cents per
decision, while GPT-6.3 takes 26--46\,s at 17 cents (Fig.~\ref{fig:cost}a).

Higher monetary cost does not necessarily improve decision
quality. At L0 strong, Sonnet reaches 67\% at 5.0 cents per decision,
versus 64\% for Opus at 7.3 cents. Opus costs eleven times as
much as Haiku at L0 weak and eight times at L3, but its lead
shrinks from nine points to an insignificant one.

\noindent\textbf{Profiling overhead.}
L2 calibration requires 13 GPU-hours per GPU type,
except for the RTX 3070, which requires 0.8 GPU-hours
because fewer models fit in its memory.
At L3, profiling requires a median of 0.8 GPU-hours per
configuration, ranging from a median of 0.4 for single-GPU
BF16 execution to 1.4 for CPU expert offloading.

Comprehensive profiling requires a median of ten
configurations per scenario, corresponding to 4.3 GPU-hours
and 0.76\,kWh. In the 103 scenarios where
both plans are feasible and measurements reduce power, they
save a median of 27\,W over exact search at L0 weak,
recovering the profiling energy after a median of 46 hours
per scenario. Measurements can be reused across scenarios.

\noindent\textbf{Selective profiling.}
Starting from estimates, we replace one configuration's
estimate at a time with its measured value and repeat the
optimization. Because this search enables GPU
sharing after configuration selection, its initial
near-optimal rate at L2 is 49\% rather than 58\%.

Profiling only selected configurations overlooks efficient
alternatives incorrectly rejected by the estimates.
As Fig.~\ref{fig:cost}b shows, this approach improves
the near-optimal rate from 49\% to 63\%, terminating
after an average of 2.4 measurements. Profiling rejected
configurations in order of increasing estimated power
instead reaches 68\% after four measurements
(1.7 GPU-hours) and 74\% after twelve, compared with
81\% under comprehensive profiling. Starting from
generic assumptions (L0 strong), which require no calibration,
reaches 70\% and 79\%, respectively. Four measurements
thus match or exceed every agent below L3 (at most 68\%).

Randomly selecting rejected configurations also reaches
68\% after four measurements, so including rejected configurations matters more than
their order.

\keyfinding{Cost of system knowledge}{
Profiling incurs substantially greater overhead than
deployment decisions. Measuring a small number of
rejected configurations improves decision quality more
than profiling only the configurations selected for
deployment.}

\subsection{Ablation and Robustness}
\label{sec:find-ablation}

\noindent\textbf{Model and GPU identities.}
We replace GPU and model names with neutral labels while
retaining all numerical specifications.
Fig.~\ref{fig:crosslevel}b shows that anonymization has
little effect on Opus, whose near-optimal rate remains
within 60--64\%, compared with 63\% using the original
names. GPT-6.3 improves from 50\% to 52--54\%, with a
statistically significant improvement when GPU names
are hidden.

Sonnet is more sensitive, losing 3--8 percentage points
(statistically significant when model names or both are hidden).
Nevertheless, all three agents remain above the best
conventional approach at L0 weak.
Specifications may still reveal identities.

\noindent\textbf{Run-to-run variability.}
In two additional runs of Opus, Sonnet, and GPT-6.3 at L0 weak
and L3, near-optimal rates change by at most 2.2 percentage
points from the original runs, and no change is statistically
significant. Near-optimality agrees with the original run in
74--75\% of scenarios for Opus and 87--89\% for Sonnet and
GPT-6.3 at L0 weak, and in 90--94\% for all three at L3.

\noindent\textbf{Sensitivity to evaluation criteria.}
With near-optimality thresholds of 1\%, 2\%, 10\%, and 20\%
instead of 5\%, the agents continue to outperform the best heuristic
or adapted policy at every knowledge level, and match or
outperform exact search below L3. When both proposed plans
use only measured configurations, their advantage over the
best heuristic or adapted policy below L3 is 9--23
percentage points. Counting host energy for either none or all
of the GPU-only configurations lowers near-optimal rates by at
most four points, and all agents still lead at all levels.

Judge~2 agrees: with specifications alone, agents propose the lowest-power plan in 53--67\% of scenarios,
compared with 39\% for the best heuristic, and in
75--83\% versus 71\% at L3.

\noindent\textbf{Other objectives and long prompts.}
In the 86 scenarios that minimize latency
or modify an existing deployment, the agents' near-optimal
rates increase from 66--72\% at L0 weak to 81--93\%
at L3, versus 41\% and 48\% for the best heuristic.

In 20 scenarios with 4K--32K-token prompts, fixed before
agent evaluation, specification-based estimates miss the
dominance of prefill energy (Section~\ref{sec:char-workload}).
Exact search and the heuristics identify near-optimal
deployments in only seven scenarios with specifications
alone, versus 17--20 for the agents.
Exact search matches the agents from L0 strong on (18--19).
With a median of four
candidates, this evidence is limited.
\section{Conclusion}
\label{sec:conclusion}
\sys{} characterizes energy-efficient multi-tenant
MoE deployment on resource-constrained heterogeneous
workstations. GPU selection introduces energy--latency
trade-offs, while CPU expert offloading primarily
addresses memory constraints. Independent configuration
selection fails to reach near-optimal deployments in
22\% of four- and six-tenant scenarios without GPU
sharing. GPU sharing reduces optimal power by at least
5\% in 36\% of power-minimizing multi-tenant scenarios.

Accurately identifying feasible configurations is
critical to deployment quality. Under limited system
knowledge, LLM agents outperform conventional heuristics
primarily by avoiding infeasible deployments. However,
selectively profiling four configurations achieves
comparable or higher decision quality at a median cost
of 1.7 GPU-hours. These findings demonstrate the value
of selective profiling, particularly for configurations
incorrectly excluded by analytical estimates.
\section*{Acknowledgment}
We used Claude to assist with code development, figure
refinement, manuscript editing, and reference verification,
and ChatGPT for language refinement. We supervised the
development process, reviewed and verified all outputs,
and take full responsibility for the content of this paper.

\bibliographystyle{IEEEtran}
\bibliography{references}

\end{document}